%% file: main.tex
\documentclass[11pt,letterpaper]{article}
\usepackage[margin=1in]{geometry}
\usepackage{amsmath,amssymb,amsthm,booktabs,graphicx,array}
\usepackage[numbers,sort&compress]{natbib}
\usepackage[hidelinks]{hyperref}
\usepackage{microtype}
\newtheorem{proposition}{Proposition}
\newcommand{\ind}{\mathbf{1}}

\title{Teach More, Teach Earlier:\\Disentangling Dose and Placement of Expert Supervision in Reasoning RL}
\author{Meiru Ye\textsuperscript{1,*}\quad Xiti Zhao\textsuperscript{2,*}\\[4pt]
\small \textsuperscript{1}Tsinghua University\\
\small \textsuperscript{2}Shanghai University of Finance and Economics\\[4pt]
\small \textsuperscript{*}Equal contribution (co-first authors).}
\hypersetup{
pdftitle={Teach More, Teach Earlier: Disentangling Dose and Placement of Expert Supervision in Reasoning RL},
pdfauthor={Meiru Ye; Xiti Zhao}
}
\date{December 17, 2026}
\begin{document}
\maketitle
\begin{center}
\small Working manuscript.
\end{center}
\begin{abstract}
Pair expert solutions with reinforcement learning, and a model's reasoning improves. But which part of the recipe is doing the work? A combined recipe entangles three choices: \emph{dose} (how much supervision), \emph{placement} (before or during RL), and \emph{adaptivity} (whether supervision is triggered by the model's own failures). Adaptivity looks like the hero: teach when the model fails. We put all three on trial with Qwen2.5-Math-7B, fixing the RL kernel, problem order, and one public reference per problem across an algebra test, a development panel, and AIME 2024. The verdict reassigns credit. A first-order account explains why: dose counts aligned updates, placement weights their exposure horizon, and the trigger only selects. Dose is the engine, visible only where there is headroom: quadrupling warm-up updates lifts AIME 2024 by 5.83 points, while a saturated development panel barely moves. Placement sets the price: replaying the demonstrations a triggered run actually chose, same order and count, before RL matches the full warm-up at 48\% of the expert updates. Adaptivity? It cuts updates but beats fixed warm-up on no panel. The trigger is a label-efficient selector, not the source of accuracy; accuracy comes from teaching more, and teaching earlier.
\end{abstract}

\section{Introduction}
Reinforcement learning with verifiable rewards learns directly from a checker: sample solutions, verify their answers, and reinforce the relatively successful ones. Group Relative Policy Optimization (GRPO) estimates this relative signal from several responses to the same problem, without a separately trained value function \citep{shao2024deepseekmath}. Yet the signal is only as good as what the current policy can sample. When every response receives the same reward, the group-relative advantage vanishes; when only some succeed, a gradient exists, but the policy may still fail often.

An expert reference solution supplies what outcome feedback alone cannot: a concrete token sequence that reaches a verified answer. That expert supervision helps is no longer in question. What remains unclear is which part of an expert-supervision recipe produces the gain, because a combined recipe moves three levers at once. \emph{Dose} is the number of supervised expert updates accumulated over training. \emph{Placement} is whether those updates precede reinforcement learning or are interleaved with it. \emph{Adaptivity} is whether the supervised problems are chosen by a state-dependent rule or fixed in advance. The most intuitive suspect is adaptivity: wait until a rollout fails, then supply the reference solution at that moment. But it is also the choice most entangled with the other two, because a rule that reacts to the current rollout changes both how many demonstrations the model receives and when it receives them.

The three axes are routinely confounded. A rule that reacts to the current rollout changes which examples the model sees and when it sees them, so comparing it with a fixed warm-up of equal maximum allowance does not isolate timing. A comparison that moves updates from before training to during training while also changing their number does not isolate placement. Separating the axes requires holding the reference set and the update count fixed while moving one factor at a time. The reward, as we will see, is a change of roles: dose turns out to be the engine, placement sets the price, and the trigger rule that motivated the decomposition is a label-efficient way of choosing demonstrations rather than the source of their accuracy.

Our experiments hold the reinforcement-learning kernel, the 256 training problems and their order, the sampling procedure, and the verifier fixed, and vary only how one public reference solution per problem is allocated. The adaptive arm interleaves online and offline optimization. Each round first performs an on-policy group-relative update; if the pre-update rollout contains at most six correct responses out of eight and the block allowance is not exhausted, the model then takes one supervised step on that problem's reference solution. The expert trajectory enters a separate likelihood objective, is never treated as a student-sampled response, and needs no teacher importance ratio. The expert step acts only on adapter parameters and preserves the autonomous optimizer state. Against this arm we run a dose ladder of fixed warm-up at 32 and 128 updates, and a matched replay control that presents the triggered arm's realized reference sequence, in the same order and count, before reinforcement learning begins. The replay control is the pivot of the story: if the trigger's value lies in \emph{when} it acts, interleaving should beat replay; if its value lies in \emph{what} it selects, replaying the same sequence up front should do at least as well.

We evaluate on three panels chosen to differ in difficulty, not to favor a method. The first is the frozen 250-problem algebra test panel of the original study, with three rollout seeds. The second is a 100-problem development panel drawn from unused official training problems, with two seeds. The third is all 30 problems of AIME 2024, with three seeds and eight samples per problem per seed, evaluated without any training on that benchmark. The AIME panel is diagnostic: the initial model solves only 3.54\% of its sampled responses, so it probes behaviour near the exploration limit rather than saturated in-distribution accuracy. That difference in headroom will prove decisive, because an effect can be real and still invisible on a panel with almost nowhere left to rise.

The results move through three turns. In distribution, the adaptive arm looks like the efficient winner: it uses about half the expert updates of fixed warm-up and stays within 0.33 points of it on the algebra test. Yet when its own realized demonstration sequence is replayed up front, replay reaches 94.33\% against 93.07\% for interleaving, with the same direction in all three seeds; and in a matched retraining that reproduces the fixed-dose arms to within 0.00 points, replay exactly ties the 128-update warm-up (95.75\% vs 95.75\%; eight wins, eight losses, 84 ties per question) while using 61.5 of 128 expert updates, 48\% of the supervision. The same test on AIME 2024 over three seeds reaches 14.03\% for replay against 14.86\% for the full warm-up ($-0.83$ points, paired interval spanning zero) and 8.89\% for pure RL ($+5.14$, interval excluding zero), while directionally exceeding the triggered run's 12.64\% by $+1.39$ points with a 30-question interval that spans zero. The trigger's contribution is therefore selection, not timing. That sets up the second turn: the dose ladder. Raising fixed warm-up from 32 to 128 updates lifts the saturated development panel by only $+1.25$ points, but on AIME 2024 it raises accuracy from 9.79\% to 15.62\%, a $+5.83$-point gain whose paired 95\% interval excludes zero, against 11.04\% for pure RL and 3.54\% for the initial model. Dose is the engine; the ceiling hid it in distribution and released it out of distribution. The final turn acquits the intuitive suspect: triggered arms use fewer updates, yet exceed fixed warm-up on no panel---$+0.33$ points on the algebra test with a two-way interval of $[-1.93,2.93]$, $-0.50$ points on the development panel, and on AIME 2024 $-3.96$ points in the initial two-seed batch and $-2.22$ points across three seeds, where the three-seed 95\% interval $[-5.00,0.83]$ spans zero.

The resolution is a simple allocation rule: select a compact set of demonstrations, apply them before reinforcement learning, and raise the dose when out-of-distribution reasoning is the target. Section~5 makes the mechanism transparent through a first-order account: dose counts aligned expert terms, placement weights each term by its exposure horizon (the rounds remaining after it is applied), and the trigger changes which references are chosen without lengthening that horizon. The paper's contributions are the decomposition that makes this rule visible and the matched evidence behind it.
\begin{enumerate}
\item \textbf{A controlled attribution.} We separate the dose, placement, and adaptivity axes and compare them under matched conditions: reference identity, order, and update count are held fixed across the placement comparison, while only dose varies across a ladder. Quadrupling supervision dose yields a $+5.83$-point out-of-distribution gain, and placing selected demonstrations before reinforcement learning preserves the high-dose accuracy at 48\% of the expert updates.
\item \textbf{Where the dose effect becomes visible.} We show that the dose effect is far easier to measure out of distribution than in distribution, where limited headroom and response granularity compress the signal.
\item \textbf{An auditable intervention and its source of gain.} We specify the sequential intervention precisely enough to audit, including the distinction between model parameters and autonomous optimizer state, and isolate the source of the gain: accumulated dose and upfront placement carry it, while a state-dependent timing rule is best read as a label-efficient selector.
\end{enumerate}
Triggered supervision and the combination of demonstrations with reinforcement learning are not claimed as new inventions. The contribution is the controlled attribution, and the practical recipe it yields.

\section{Related Work}
\paragraph{Group-relative policy learning.}
PPO constrains policy updates with a clipped surrogate objective \citep{schulman2017ppo}. DeepSeekMath introduces GRPO to estimate advantages from within-problem response groups \citep{shao2024deepseekmath}. We use a simple single-update implementation of this objective, with no KL or entropy term; consequently, our observations about zero-advantage groups apply to this implementation, not to every system called GRPO. The Qwen2.5-Math report defines the model family used here \citep{yang2024qwen}, and we do not reproduce its large-scale training pipeline.

\paragraph{Learning from demonstrations and generated reasoning.}
Combining demonstrations with reinforcement learning predates reasoning language models. Deep Q-learning from Demonstrations integrates demonstration learning with subsequent interaction \citep{hester2018dqfd}, and STaR iteratively generates and learns from reasoning traces \citep{zelikman2022star}. These methods differ in objectives and data collection, but they make one point clear: mixing supervised and reinforcement signals is not, by itself, a novelty claim. Our expert material is a fixed public reference solution from MATH \citep{hendrycks2021math}---not a newly queried teacher, and not a student-generated rationale.

\paragraph{Selective supervision during reasoning and agent training.}
A growing line of work targets the blind spots of autonomous exploration. ReLIFT collects problems that rollouts fail, builds a supervised buffer, and alternates supervised and online updates \citep{ma2026relift}. MIFO applies dynamic supervision to difficult problems, selects high-entropy tokens, and protects parameters important to the reinforcement objective to limit forgetting \citep{yuan2026mifo}. TSRL triggers supervised learning on difficult failed states during continual agent training \citep{fu2026tsrl}. TREK selects verified proposals for low-pass-rate prompts using student likelihood, applies short forward-KL distillation, and resumes on-policy GRPO \citep{xu2026trek}. Group Contrastive Policy Optimization instead uses golden answers and failed samples in a proximal contrastive objective for all-zero groups \citep{wu2026gcpo}, while MOER supplies an expert prefix and rolls back failed continuations under separate on- and off-policy objectives \citep{zhong2026moer}. A related line changes the strength rather than the timing of expert influence: CHORD weights a joint objective globally and per token \citep{zhang2026chord}, and SRFT combines demonstrations with self-generated rollouts under an entropy-based weight \citep{fu2026srft}; UFT places supervised and reinforcement fine-tuning in a single optimization view \citep{liu2025uft}. Adaptive, failure-triggered teaching is therefore an established direction, and the ingredients of our adaptive arm are not new.

\paragraph{Placement as a separate question.}
Whether expert material should precede or accompany reinforcement learning has been examined directly. A systematic comparison of expert-trajectory utilization for mathematical reasoning separates the supervised starting point from later reinforcement plasticity, and reports that in its setting a sequential supervised-then-reinforced schedule outperforms synchronous mixing \citep{ding2026rethinking}. That finding points the same way as the matched replay control below, and it is why we treat placement as a first-class axis rather than as an implementation detail of an adaptive rule.

Our study differs in what it holds fixed: one public reference per training problem, a correct-count threshold that includes partially successful groups, and an expert update implemented as separate clipped SGD on adapter parameters with the autonomous optimizer state preserved. The follow-up evaluation matches the selected references, their order, and their count across the placement comparison, and separately varies only the number of warm-up updates. None of the methods above is reproduced here, so we claim neither head-to-head superiority nor a state-of-the-art comparison. The relationship is methodological: prior work supplies the ingredients and conflicting evidence about their ordering, while our experiments separate how much supervision is applied from where it is applied, and show that the gains are carried by dose and placement rather than by a state-dependent selection rule.

\section{Setting and Objectives}
Attribution needs a contract. Before introducing any allocation rule, we write down the autonomous objective, the expert objective, and the trainable state, so that every later comparison changes only how reference solutions are allocated.

\subsection{Verifiable rewards and the autonomous update}
Let $\pi_\theta(y\mid x)$ denote the student policy and $v(x,y)\in\{0,1\}$ a verifier. For problem $x_k$ at round $k$, we sample $G$ responses and compute rewards $r_{k,i}=v(x_k,y_{k,i})$. Group-relative advantages use the population standard deviation within the group:
\begin{equation}
 \bar r_k=\frac1G\sum_{i=1}^{G}r_{k,i},\qquad
 s_k=\sqrt{\frac1G\sum_{i=1}^{G}(r_{k,i}-\bar r_k)^2},\qquad
 A_{k,i}=\frac{r_{k,i}-\bar r_k}{s_k+\epsilon_s}.
\end{equation}
Advantages are detached from the optimization graph. Let $\tilde\pi_\theta$ denote the distribution at rollout temperature $0.8$. For response token $t$, define
\begin{equation}
 \rho_{i,t}(\theta)=
 \frac{\tilde\pi_\theta(y_{i,t}\mid x,y_{i,<t})}
 {\tilde\pi_{\theta_{\mathrm{old}}}(y_{i,t}\mid x,y_{i,<t})}.
\end{equation}
The minimized autonomous loss is
\begin{equation}\label{eq:rl}
 \mathcal L_R(\theta)= -\frac1G\sum_{i=1}^{G}\frac1{T_i}
 \sum_{t=1}^{T_i}
 \min\!\left\{\rho_{i,t}A_i,\,
 \operatorname{clip}(\rho_{i,t},1-\epsilon,1+\epsilon)A_i\right\}.
\end{equation}
Each response is normalized by its own token count $T_i$ before averaging across responses. We set $G=8$, $\epsilon_s=10^{-8}$, and $\epsilon=0.2$. There is no KL penalty or entropy bonus. Each round performs a single AdamW update, with old log probabilities computed before the update. At its initial ratio of one, clipping is locally inactive; this implementation is not multi-epoch PPO.

\subsection{Expert likelihood and trainable state}
For a reference response $y^E$, the expert objective is
\begin{equation}\label{eq:sft}
 \mathcal L_E(\theta;x,y^E)=
 -\frac1{T_E}\sum_{t=1}^{T_E}\log\pi_\theta(y_t^E\mid x,y_{<t}^E).
\end{equation}
It uses temperature-one probabilities and includes the response and end-of-sequence token, excluding the prompt and padding. ``Expert'' names the provider of the reference solution, not an online teacher service.

The backbone is frozen in BF16, and the trainable parameters $\theta$ are FP32 LoRA adapters \citep{hu2021lora}. Write the full autonomous state as $S_k=(\theta_k,\omega_k)$, where $\omega_k$ collects optimizer moments, scheduler state, reinforcement-learning counters, data position, and random-number-generator states. Separating $\theta$ from $\omega$ makes the intervention contract explicit: an expert step changes the parameters while preserving the autonomous training machinery.

\section{The Adaptive Arm: Reward-Triggered Sequential Supervision}
The adaptive arm is the recipe a practitioner would try first: watch the current policy, and teach it the reference solution exactly when its rollout reveals failure. To test whether that intuition produces the gain, the rule must be stated precisely enough to reproduce---and to compare against fixed-dose controls.

\subsection{The trigger and its scope}
Let $C_k=\sum_{i=1}^{G}r_{k,i}$ be the correct count. For threshold $h$, previous expert-step count $b_k$, and allowance $B_E$, define
\begin{equation}\label{eq:gate}
 z_k=\ind[C_k\le h]\,\ind[b_k<B_E].
\end{equation}
The pilot compares $h=4$ (D4) with $h=6$ (D6), both with $B_E=8$. The latter admits groups with five or six successful responses in addition to those covered by the former. The gate reads only rewards on the current training problem; it does not consult evaluation outcomes, select among alternative references, or train a separate scheduling network.

The correct count is cheap: verification is already part of the autonomous round, and the count can be reconstructed from logs. Yet an empirical fraction such as $6/8$ is not a precise estimate of the underlying success probability, and the allowance couples decisions across rounds---an early intervention can consume the chance to intervene later.

\subsection{An expert update after the autonomous step}
First apply the autonomous update,
\begin{equation}
 (\theta_k^R,\omega_{k+1})=U_R(S_k;x_k).
\end{equation}
If $z_k=1$, compute a supervised gradient at the resulting parameters and apply one momentum-free SGD step:
\begin{equation}\label{eq:expert}
 g_k=\nabla_\theta\mathcal L_E(\theta_k^R;x_k,y_k^E),\qquad
 \bar g_k=\frac{g_k}{\max(1,\|g_k\|_2/c)},\qquad
 \theta_{k+1}=\theta_k^R-\eta_E\bar g_k.
\end{equation}
Here $c=1$ and $\eta_E=0.01$; otherwise $\theta_{k+1}=\theta_k^R$. The expert step does not call the RL optimizer, advance its scheduler, or increment its counters. Random states and training mode are restored, and gradient buffers are cleared before continuing.

The gate deliberately reads pre-RL samples, while the expert gradient is evaluated after the RL update. This within-round lag avoids an extra rollout group, at the cost of not measuring the exact post-RL success probability. Subsequent rounds generate fresh trajectories from the new parameters; expert gradients are never followed by optimization on cached pre-intervention responses.

\begin{figure}[t]
\centering
\fbox{\begin{minipage}{0.93\linewidth}
\textbf{Algorithm 1: Sequential reward-triggered expert supervision}\\[4pt]
\textbf{Input:} initial state $S_0$, training problems with references, group size $G$, threshold $h$, allowance $B_E$, rounds $K$.
\begin{enumerate}
\item Set the expert-step counter $b=0$.
\item For $k=1,\ldots,K$:
  \begin{enumerate}
  \item Sample $G$ responses to $x_k$ from the current policy; verify them.
  \item Compute $C_k$, detached advantages, and $z_k$ from Eq.~\eqref{eq:gate}.
  \item Take one autonomous AdamW step using Eq.~\eqref{eq:rl}.
  \item If $z_k=1$, preserve the autonomous state, apply Eq.~\eqref{eq:expert} to the current reference, restore random state and mode, and increment $b$.
  \item Clear gradient buffers and proceed to a fresh rollout.
  \end{enumerate}
\item Save the final parameters; evaluate without reference solutions in the input.
\end{enumerate}
\end{minipage}}
\caption{The pilot algorithm. In the longer frozen study, the allowance is reset at each 16-round block, an explicitly declared extension.}
\end{figure}

\subsection{Baselines and what they compare}
Pure RL (R) performs only autonomous updates. Fixed warm-up (F) applies the same expert update to eight predetermined references before the first RL round, then runs the same 16 autonomous rounds. F and the dynamic methods share the reference pool, expert learning rate, and clipping rule, but can differ in reference identity, update count, and placement.

An earlier MO3 proposal considered replacing a student response with an expert response inside a group and raising the upper clipping bound. That proposal is not the implementation evaluated here. A separate likelihood objective avoids treating an expert response as an on-policy student sample; the old student's probability of expert tokens is not, by itself, an importance correction for the teacher's generating distribution.

The pilot matches RL rounds, not total compute. The expert allowance defines the experimental recipe, not a wall-clock limit; fewer supervised steps measure supervision dose, and do not by themselves imply a proportional reduction in GPU time.

\section{A Mathematical Account of Dose, Placement, and Triggering}
The experiments pull three levers: how many expert updates are applied (dose), when they are applied relative to reinforcement learning (placement), and which problems trigger them (adaptivity). Before turning to measurements, we record what a first-order account predicts for each lever. The account is deliberately stylized---local smoothness and bounded step norms, not a convergence theorem for nonconvex training. Its role is to explain the direction of the empirical orderings and to clarify what the measurements identify. We begin with three observations about why a triggered expert step is not automatically beneficial.

\subsection{Constant rewards remove the current policy-gradient signal}
\begin{proposition}\label{prop:zero}
If every reward in a group is equal, the current gradient of Eq.~\eqref{eq:rl} is zero.
\end{proposition}
\begin{proof}
Equal rewards imply $r_i=\bar r$ and hence $A_i=0$ for all $i$. Both terms in every clipped minimum and their parameter gradients are zero. Their average is therefore zero.
\end{proof}
The statement covers both all-incorrect and all-correct groups and relies on the absence of additional regularizers. It does not imply that the parameters stay put: when the current gradient is zero, AdamW can keep moving them using existing moments. Our implementation explicitly supplies zero gradients and advances the optimizer in such rounds, retaining this behaviour.

Under an independent Bernoulli approximation with response success probability $p$,
\begin{equation}
 \Pr(C=0\ \text{or}\ C=G)=(1-p)^G+p^G.
\end{equation}
This is a finite-group limitation of relative rewards, not an upper bound on the model's reasoning ability, and it does not prove that an expert step will improve performance. D6 excludes all-correct groups and can still skip an all-incorrect group if its allowance is exhausted.

\subsection{What a broader threshold changes}
Before exhaustion of the allowance, the same approximation gives
\begin{equation}
 P_h(p)=\Pr(C\le h)=\sum_{j=0}^{h}\binom Gj p^j(1-p)^{G-j}.
\end{equation}
For $G=8$, the additional triggering probability of D6 is
\begin{equation}
 P_6(p)-P_4(p)=56p^5(1-p)^3+28p^6(1-p)^2\ge0.
\end{equation}
\begin{proposition}
For the same reward vector and unexhausted allowances, every D4 triggering event is also a D6 triggering event.
\end{proposition}
\begin{proof}
The event $\{C\le4\}$ is a subset of $\{C\le6\}$.
\end{proof}
The qualification ``same reward vector'' matters. Once one policy receives an extra expert update, later rollout distributions can diverge; actual intervention counts along two training trajectories need not obey an inclusion relation, especially with finite allowances. Replaying a stricter run's logged rewards through a broader gate is not the same as running the broader method.

In the newly admitted states, the autonomous gradient need not vanish. Supervision is therefore not limited to rescuing zero-signal rounds: it also offers a verified target when the model is partially successful. Whether that helps depends on reference quality, model state, and the interaction with subsequent policy updates.

\subsection{Fitting a reference is not a terminal guarantee}
Let $J(\theta)$ denote expected success on the target distribution. If its gradient is locally $L$-Lipschitz, a standard smoothness bound gives
\begin{equation}\label{eq:smooth}
 J(\theta-\eta_E\bar g)-J(\theta)
 \ge -\eta_E\langle\nabla J(\theta),\bar g\rangle
       -\frac{L\eta_E^2}{2}\|\bar g\|_2^2.
\end{equation}
Thus a sufficient local condition for improvement is that the negative expert-gradient direction align strongly enough with the target-success gradient. A decrease in expert negative log likelihood alone does not establish this condition; neither $L$ nor the target gradient is estimated here, and Eq.~\eqref{eq:smooth} is not a convergence theorem.

The remaining RL steps change the state and sampling distribution again. Immediate reference fitting, intervention frequency, and terminal evaluation are therefore separate observables; more nonzero-advantage groups or a larger reward variance can make learning possible without ensuring better generalization.

\subsection{Dose is the number of aligned updates}\label{sec:MATHdose}
Let $v_E(\theta)=-\bar g(\theta)$ denote the parameter-change direction of one expert step, so $\|\Delta\theta_E\|=\eta_E\|v_E\|\le\eta_E$ by the norm cap in Eq.~\eqref{eq:expert}. Consider a realized training trajectory and apply the mean value theorem to every parameter step. The terminal target objective satisfies the exact telescoping identity
\begin{equation}\label{eq:decomp}
 J(\theta_K)-J(\theta_0)
 = \sum_{j=1}^{T}\langle \nabla J(\xi_j), \Delta\theta_{E,j}\rangle
 + \sum_{k=1}^{K}\langle \nabla J(\zeta_k), \Delta\theta_{R,k}\rangle,
\end{equation}
where $T$ is the number of expert updates, $K$ the number of RL rounds, $\Delta\theta_{E,j}$ and $\Delta\theta_{R,k}$ are the expert and RL parameter displacements, and $\xi_j,\zeta_k$ are intermediate parameter points on the corresponding segments. Write $v_{E,j}=\Delta\theta_{E,j}/\eta_E$, so $\|v_{E,j}\|\le1$, and define the alignment of expert update $j$ by
\begin{equation}
 \kappa_j=\frac{\langle\nabla J(\xi_j),v_{E,j}\rangle}
 {\|\nabla J(\xi_j)\|\,\|v_{E,j}\|}\in[-1,1].
\end{equation}
The expert contribution is then
\begin{equation}\label{eq:dose}
 \Delta J_E=\eta_E\sum_{j=1}^{T}\kappa_j\|\nabla J(\xi_j)\|\,\|v_{E,j}\|,
 \qquad |\Delta J_E|\le\eta_E\sum_{j=1}^{T}\|\nabla J(\xi_j)\|.
\end{equation}
Dose enters Eq.~\eqref{eq:dose} in one way only: as the number of terms. When the reference distribution and the state distribution are held roughly fixed, a warm-up with $T=128$ contributes four times as many terms as one with $T=32$, which is the model's prediction for the dose ladder. The bound also marks the limits: each update moves the target objective by at most $\eta_E\|\nabla J\|$, its sign is governed by alignment $\kappa_j$, and curvature along the path is absorbed into the intermediate points $\xi_j$. More updates are therefore not automatically better. If adding warm-up to a triggered schedule changes which problems trigger and pushes the policy into states where expert gradients align less well with the target, the added terms can lower $\Delta J_E$ even as $T$ grows. This is the mathematical counterpart of the hybrid arms: more expert updates than D6, lower scores.

\subsection{Placement weights each update by its exposure horizon}\label{sec:MATHplacement}
Now separate placement from dose. Fix a multiset of $T$ selected reference updates. An update applied before RL is followed by all $K$ RL rounds; an update applied after round $k$ is followed by only $K-k$ rounds. Let $V_h(\theta)$ denote the expected terminal objective when $h$ autonomous rounds remain and the policy starts at $\theta$, with $V_0(\theta)=J(\theta)$. The marginal value of an expert step at horizon $h$ is $\Delta_h(\theta,\delta)=V_h(\theta+\delta)-V_h(\theta)$, with first-order form $\Delta_h\approx\langle\nabla V_h(\theta),\delta\rangle$.

Because every remaining round samples trajectories from the current policy and updates it, an earlier perturbation is present in the sampling distribution of all later rounds. We summarize this by an exposure weight $w_h\ge0$, normalized so that a fully front-loaded update has $w_K=1$, and define the effective dose
\begin{equation}\label{eq:effdose}
 D_{\mathrm{eff}}=\sum_{j=1}^{T}\kappa_j\,w_{h_j}\,\|v_{E,j}\|,
 \qquad \Delta J_E\approx\eta_E\|\nabla J(\theta)\|\,D_{\mathrm{eff}}.
\end{equation}
\begin{proposition}\label{prop:horizon}
For the same $T$ reference updates with fixed per-reference alignments and a nondecreasing exposure weight $w_h$, front-loading all updates before RL maximizes $D_{\mathrm{eff}}$.
\end{proposition}
\begin{proof}
Each front-loaded update has horizon $K$, while each interleaved update has horizon $K-k_j\le K-1$. Termwise $w_K\ge w_{K-k_j}$, and summing preserves the inequality.
\end{proof}
Equivalently, later RL rounds do not erase an earlier update more than they would a later one. For intuition, the simplest parametric family satisfying monotonicity is linear exposure, $w_h=1+\lambda h$ with $\lambda\ge0$: if every remaining round converts a further fraction $\lambda$ of the perturbation into target progress, moving one update from after round $k$ to before RL changes its weight from $1+\lambda(K-k)$ to $1+\lambda K$, a gain of $\lambda k$. The matched replay comparison measures exactly this reordering with references and $T$ held fixed. It predicts $Y-D\ge0$ without invoking any state-dependent benefit of late timing; the model does not sign the alignment difference between the two application states, and states that the only route by which late timing can win is a sufficiently higher $\kappa_j$ at the later state. In Panel B, replay is ahead despite that possibility, so the horizon term dominates in this setting.

Two front-loaded schedules share $w_K=1$: replay matches or exceeds a warm-up with roughly twice its update count ($61.5$ against $128$ in the matched retraining; $64.67$ against $128$ in Panel B). Within the linear range of Eq.~\eqref{eq:effdose}, this requires the selected references to carry on average about twice the alignment of the predetermined ones, with saturation of the accuracy map near the ceiling contributing as well.

\subsection{The trigger is a selector, not a source of horizon}\label{sec:MATHtrigger}
Combining Eqs.~\eqref{eq:dose} and~\eqref{eq:effdose}, the adaptive arm affects three quantities: it caps the number of updates through $B_E$, shifts the times $t_j$ later and scatters them, and changes the alignments $\kappa_j$ through the gate $C_k\le h$, which chooses problems on which the current policy fails. The gate contains no term that raises the exposure horizon above $w_K$, and it cannot allocate more than $B_E$ updates per block. Its only positive channel is selection: choosing references with larger alignment or larger expert-gradient norm than a predetermined schedule. The model therefore makes two predictions. First, conditional on the same realized reference sequence and count, a triggered trajectory cannot outperform its front-loaded replay unless the later states have higher alignment. Second, against a fixed warm-up of larger dose, the trigger can match accuracy in distribution by raising per-update alignment while using fewer updates, but it should not exceed the fixed schedule on a panel where accuracy still responds to dose. Both predictions match the measurements: $Y$ reaches $94.33\%$ against $93.07\%$ for $D$ in Panel B ($Y6$ $95.75\%$ against $D6$ $95.25\%$ in the matched retraining), while on AIME 2024 $Y$ averages $14.03\%$ across three seeds against $12.64\%$ for $D6$ and $14.86\%$ for $F128$, and on Panel B $D$ uses $194$ updates against $384$ for $F$.

Selection is the label-efficient part: the gate buys more alignment per update, and replay shows that reusing the selected sequence up front captures the same accuracy at the maximal horizon. We do not measure $\kappa_j$ directly, so ``selection raises alignment'' is an interpretation consistent with effective-dose accounting, not a separately verified gradient-level mechanism.

\subsection{Why the dose effect is larger out of distribution}\label{sec:MATHood}
Finally, the panel asymmetry follows from bounded accuracy and headroom. For a panel $P$, let $A_P(\theta)$ be mean response accuracy. Any intervention can raise it by at most the remaining error mass:
\begin{equation}\label{eq:headroom}
 0\le A_P(\theta')-A_P(\theta)\le 1-A_P(\theta).
\end{equation}
If expert dose reduces the error probability by a relative fraction $\tau_P(m)\in[0,1]$, then $A_P(m)=A_P(0)+\tau_P(m)(1-A_P(0))$, so a fixed relative error reduction produces an absolute gain proportional to the available error mass $1-A_P(0)$. Within the dose ladder, the low-dose arm leaves $5.50$ points of headroom on the development panel ($94.50\%$) but $90.21$ points on AIME 2024 ($9.79\%$), a factor of $16.4$. The observed gains, $+1.25$ versus $+5.83$ points, correspond to reducing the remaining error by $22.7\%$ and $6.5\%$ respectively. The larger out-of-distribution gain therefore does not require a larger relative error reduction: it is what a bounded accuracy metric yields when residual error is an order of magnitude larger. Put differently, the dose effect is not absent in distribution; it is compressed against the ceiling. Measurement resolution compounds this: on the development panel each arm has 400 responses, so a single response is $0.25$ points and a five-response difference sits inside sampling noise, whereas on AIME 2024 the paired question-level 95\% interval for F32$-$F128 is $[-9.6,-2.7]$ points, excluding zero.

These calculations are consequences of measurement, not additional assumptions. Together with the effective-dose account they explain the three empirical orderings: the dose ladder adds aligned terms within one schedule family; matched replay wins with the same terms and a larger horizon; and adaptive triggering changes the chosen references and the number of terms but not the horizon. The account does not estimate $\kappa_j$, $w_h$, or $\tau_P(m)$; it is a post-hoc organizing model, not an independently verified mechanism. It does yield testable predictions: gradient-level diagnostics should show higher expert-gradient alignment on triggered references, and an equal-dose reference set covering a broader range of problem types should show diminishing returns as residual error falls.

\section{Exploratory Short-Run Study}
\subsection{Model, data, and evaluation}
We use Qwen2.5-Math-7B, not its instruction-tuned variant, with rank-32, alpha-64, dropout-zero LoRA on the attention query/key/value/output projections and the MLP gate/up/down projections. There are 80,740,352 trainable parameters. Each independent branch runs on one A100 80GB GPU with a Transformers/PEFT implementation; these experiments are not presented as a distributed veRL integration.

The pilot trains on 16 MATH algebra problems on linear relationships and equation elimination, one per round, for 16 rounds. Public reference solutions were checked by equation transcription, symbolic solution, and answer verification. The evaluation panel contains 15 other same-skill problems with disjoint IDs. We have not established independent problem-family labels or ruled out overlap with base-model pretraining.

The panel served the initial D4 experiment and was then reused to evaluate D6 after the earlier results had been inspected. We therefore call it a \emph{development panel}, not an independent test set: the threshold comparison measures behaviour on a common panel, but its selection history rules out treating the winning threshold as an unbiased benchmark choice.

\begin{table}[t]
\centering
\caption{Shared pilot settings. Prompt limits reject overlong inputs rather than truncating them.}
\label{tab:config}
\begin{tabular}{ll}
\toprule
Setting & Value\\
\midrule
Rollout seeds & 1201, 1213\\
RL problems / rounds / group size & 16 / 16 / 8\\
AdamW learning rate / betas & $10^{-5}$ / $(0.9,0.999)$\\
AdamW epsilon / weight decay & $10^{-8}$ / 0\\
RL gradient norm cap & 1\\
Expert SGD learning rate / norm cap & 0.01 / 1\\
Expert updates & F: 8; D4 and D6: at most 8\\
Sampling temperature / top-$p$ / top-$k$ & 0.8 / 1 / 0\\
Maximum prompt / generated tokens & 2048 / 2048\\
Evaluation per seed and method & 15 problems $\times$ 4 responses\\
\bottomrule
\end{tabular}
\end{table}

The two training seeds vary rollout randomness, not adapter initialization. Methods share the corresponding initial adapter weights, training problem order, and evaluation prompt/seed pairs. Each evaluation problem receives four responses in two batches of two, with only the problem and a generic solution instruction as input; the reference is absent from the model input.

The verifier extracts the first complete final-answer box and applies mathematical equivalence checking; unsupported or malformed answers, truncations, and incorrect answers receive zero. Generation also stops at supported end conditions, including a complete answer box, a subsequent problem header, or end-of-sequence, and raw responses are retained. We report mean sampled response accuracy, an estimate of pass@1, rather than pass@4 or majority-vote accuracy:
\begin{equation}
 \widehat J_a=\frac1{SQM}\sum_{s=1}^{S}\sum_{q=1}^{Q}
 \sum_{m=1}^{M}v^a_{s,q,m},\qquad (S,Q,M)=(2,15,4).
\end{equation}
Although the denominator is 120 responses per method, there are only 15 distinct evaluation problems and two trained trajectories.

\subsection{Comparisons and integrity checks}
The initial experiment trained R, F, and D4 for both seeds and produced 360 evaluation responses; F's eight warm-up references were predetermined by selecting alternating positions in the frozen training order. The subsequent experiment trained only D6, producing another 120 responses and reusing the frozen R, F, and D4 controls. The reported comparison therefore comprises eight trained models and 480 distinct evaluation responses, without counting reused controls twice.

Initial weights, inputs, implementation versions, and control outputs are bound by recorded hashes. Checks cover state restoration, zero-dose identity, zero-advantage Adam semantics, and evaluation-state preservation; prompt and sampling-seed pairs are verified when outputs are compared. The shared software stack is PyTorch 2.5.1+cu121, Transformers 4.53.3, and PEFT 0.19.1. Runs finish after their specified training and evaluation workloads, with no GPU-hour stopping rule.

\subsection{Results}
\begin{table}[t]
\centering
\caption{Complete pilot outcomes on the reused development panel. Expert counts correspond to seeds 1201 and 1213. Differences are descriptive.}
\label{tab:results}
\begin{tabular}{lrrrr}
\toprule
Method & Seed 1201 & Seed 1213 & Pooled accuracy & Expert steps\\
\midrule
R: pure RL & 46/60 & 44/60 & 75.00\% & 0, 0\\
F: fixed warm-up & 46/60 & 46/60 & 76.67\% & 8, 8\\
D4: trigger $C\le4$ & 44/60 & 46/60 & 75.00\% & 3, 3\\
D6: trigger $C\le6$ & 46/60 & 48/60 & 78.33\% & 4, 6\\
\bottomrule
\end{tabular}
\end{table}

\begin{figure}[t]
\centering
\includegraphics[width=\linewidth]{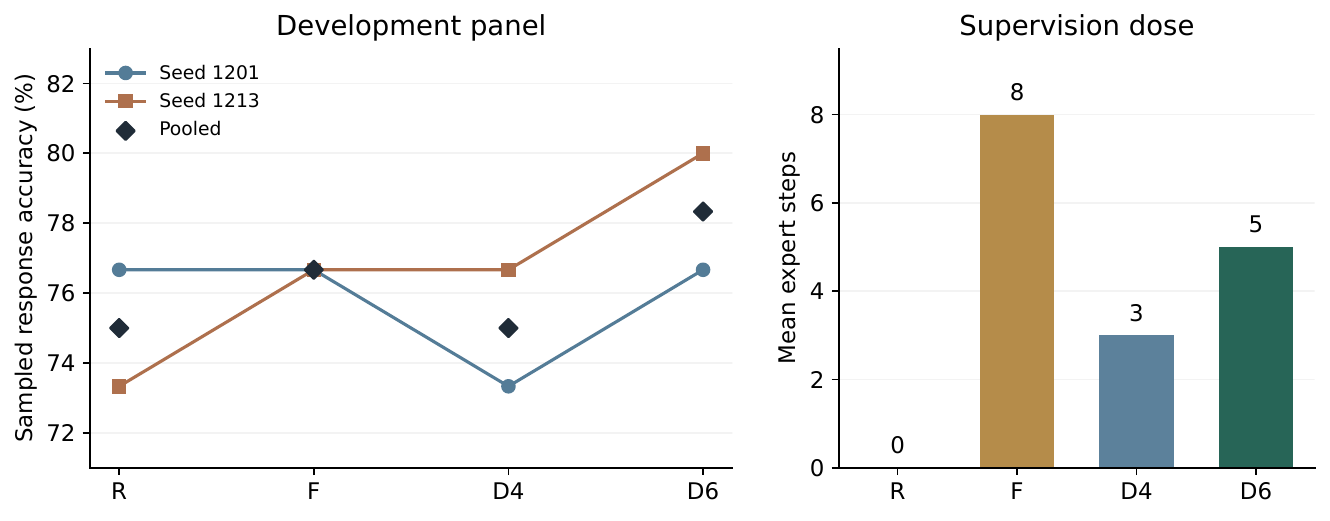}
\caption{Observed pilot accuracy and supervision dose. Lines connect paired rollout seeds, not repeated independent datasets. Bars on the right show mean expert-step counts. No confidence intervals are inferred from two seeds.}
\label{fig:pilot}
\end{figure}

D6 obtains 94 correct responses, against 90 for R, 92 for F, and 90 for D4 (Table~\ref{tab:results}). Its pooled advantage is 3.33 percentage points over R and D4 and 1.67 points over F. Against D4, both seeds gain exactly two correct responses; against R and F, seed 1201 ties while seed 1213 improves. The evidence therefore supports a higher development-panel average, not strict superiority over every baseline in every seed.

The paired outputs add resolution. D6 versus D4 has two incorrect-to-correct changes and no correct-to-incorrect changes in each seed. Against R, seed 1201 has one change in each direction, while seed 1213 has four improvements and no regressions. These are response changes under a fixed sampling coupling; they do not establish that a problem has been permanently learned or forgotten.

Fixed warm-up's 76.67\% shows that predetermined demonstrations can also help in this setting, while D4 receives expert updates but matches R's pooled result. Taken together, the observations reveal sensitivity to the intervention recipe rather than a guarantee that more supervision helps.

\subsection{Intervention trajectories and interpretation}
D4 intervenes at rounds 5, 8, and 15 in both seeds. D6 intervenes at rounds 5, 8, 13, and 15 for seed 1201, and at rounds 3, 5, 8, 11, 15, and 16 for seed 1213. These are actual trajectories from separately trained policies, not counterfactual counts computed from a common reward log.

D6 averages five expert steps against eight for F, a 37.5\% reduction in supervised update count. That is compatible with selective supervision but does not demonstrate a corresponding compute saving: rollout lengths, parameter trajectories, and generation costs can differ, and neither total compute nor wall-clock time is matched here.

The gain over F is only two correct responses out of 120, and D6 differs from F in the selected references, their number, and their placement. The pilot cannot say which change explains the difference; it motivates the next experiment rather than resolving the attribution question.

\section{Frozen-Protocol Evaluation on Algebra}\label{sec:followup}
The short-run pilot leaves the central question open: its gain over fixed warm-up could come from the selected references, their number, or their placement. The frozen-protocol evaluation was designed to answer that attribution question directly rather than to add another leaderboard row. Its matched replay control is the pivot of the story: the same demonstrations, in the same order and count, moved from interleaved updates to an upfront warm-up.

The design was frozen internally before its new evaluation outcomes were observed; it is not represented as a public preregistration. The complete analysis finished on December 13, 2026. All 14 training tasks and 44 evaluation tasks passed the recorded completion checks, yielding 21,200 evaluation responses: 3,200 for Panel A and 18,000 for Panel B across all checkpoints. Interrupted attempts were retained separately and excluded from these totals; completed artifacts were reused after hash verification during worker migrations, and missing completion markers required rerunning the affected task rather than counting partial answers.

\subsection{A demonstration-matched replay control}
For a completed dynamic trajectory D, record the ordered sequence of references on which it actually performed expert updates. A new branch Y starts from the common initial parameters, applies that entire sequence as warm-up under the same expert update rule, and then runs the specified RL rounds.

At the final endpoint, D and Y match demonstration identity, content, order, and count. They differ in when the demonstrations are applied, the parameter states at application, and the ensuing interaction with RL. D--Y therefore probes the effect of interleaving a fixed selected sequence with RL rather than replaying it up front. It does not isolate timing from all state-dependent interactions.

Y is constructed retrospectively from D's realized trajectory. It is a diagnostic control, not a deployable policy with information available at training start. Matching D's selected sequence also conditions on one dynamic run's choices; a positive D--Y difference would not by itself prove that the online gate is optimal, or that it outperforms all nonadaptive schedules.

\subsection{Two independent evaluation panels}
Panel A retains the completed 16-round R, F, and D6 models and adds Y for each of the two pilot seeds. It evaluates 100 official MATH algebra test problems, 20 per difficulty level and four responses per problem. The panel is independent of the old development questions; its broader algebra scope differs from the earlier linear-relationship panel, so its absolute accuracy should not be subtracted directly from the pilot accuracy.

Panel B expands training to 256 algebra problems, excluding historically frozen experimental IDs. The frozen order contains 52 level-3 problems and 51 at each other level. Three rollout seeds, 1301, 1319, and 1327, share the initial adapter weights. Each branch trains for 256 rounds and saves checkpoints at rounds 64, 128, and 256.

R performs pure RL. F receives 128 fixed, distinct demonstration updates before RL. D uses $h=6$ and permits at most eight expert updates in each 16-round block; resetting the allowance per block is a declared extension from the short pilot. Y replays D's full realized expert sequence before starting its own 256 RL rounds. The Panel B test set contains 250 problems, 50 per difficulty, disjoint from Panel A, with two responses per problem and checkpoint.

At rounds 64 and 128, Y has already seen all demonstrations selected by D over the complete 256-round run, so intermediate D--Y curves do \emph{not} compare equal accumulated demonstration doses. Only the final endpoint matches total content, order, and count. F remains a conventional warm-up baseline, and its difference from D does not identify intervention timing.

\subsection{Eligibility and analysis}
Test problems are deduplicated against all official training problems using normalized text. The frozen eligibility rules exclude image-dependent questions, unscorable reference answers, disagreement between the first and last reference answer boxes, and overlong prompts or references. Sampling depends on data and tokenizer properties, not model scores. The target population is therefore eligible, difficulty-balanced algebra problems, not the unfiltered MATH benchmark; pretraining contamination and unseen mathematical templates remain unverified.

All training tasks finished before evaluation began. Failure records were retained, and the final analysis required every task, output hash, response key, paired prompt/seed, and D/Y demonstration sequence to pass the frozen checks. The primary endpoint is round 256 in Panel B, with D--Y as the attribution comparison and D--R as the common-primary benefit comparison; D--F and earlier checkpoints are secondary descriptive analyses. Our emphasis on the observed D--F supervision-count tradeoff does not promote that comparison to a prespecified primary endpoint.

The metric first averages response correctness within each problem, then averages across problems. Reporting includes each rollout seed, seed means and ranges, paired problem bootstraps stratified by difficulty, and two-way bootstraps that resample both training seeds and problems. The protocol specifies 10,000 resamples and 97.5\% intervals for each of the two primary comparisons, with a Bonferroni adjustment for nominal family-wise coverage. Bootstrap stability remains limited with three seeds; the number of sampled responses must not be mistaken for the number of independent trained models.

Additional outcomes include expert-update and token counts, training time, GPU hours, per-difficulty accuracy, verifier failure categories, and the proportion of zero-advantage training rounds. These measurements characterize the intervention's behaviour and actual cost. The study matches RL rounds rather than total compute, and holds the development-selected threshold fixed instead of searching again.

\subsection{Final accuracy and supervision dose}
\begin{table}[t]
\centering
\caption{Panel B at the prespecified 256-round endpoint. Each seed contributes 500 responses to the same 250 problems. The mean equals pooled accuracy because denominators are equal. Expert counts follow seed order; Y uses D's realized references.}
\label{tab:final}
\small
\begin{tabular}{lrrrrl}
\toprule
Method & 1301 & 1319 & 1327 & Mean & Expert steps\\
\midrule
R: pure RL & 426/500 & 468/500 & 420/500 & 87.60\% & 0, 0, 0\\
F: fixed warm-up & 459/500 & 463/500 & 469/500 & 92.73\% & 128, 128, 128\\
D: MO3 & 469/500 & 460/500 & 467/500 & 93.07\% & 69, 54, 71\\
Y: matched replay & 475/500 & 466/500 & 474/500 & 94.33\% & 69, 54, 71\\
\bottomrule
\end{tabular}
\end{table}

At the final endpoint, MO3 produces 1,396 correct responses out of 1,500, against 1,314 for R and 1,391 for F (Table~\ref{tab:final}). Its mean gains are 5.47 percentage points over R and 0.33 points over F. The first is a substantial observed difference in this setting; the second corresponds to five additional correct responses. Neither should be discarded merely because an uncertainty interval includes zero, nor read as a guaranteed gain in a new training run.

The corresponding supervision count is $69+54+71=194$ expert updates for D against $3\times128=384$ for F, a reduction of $1-194/384=49.48\%$, with mean counts of 64.67 and 128 per run. D therefore pairs a slightly higher observed endpoint mean with roughly half as many expert updates as F. This is a descriptive accuracy--supervision tradeoff, not a noninferiority or equivalence test, and update count measures neither supervised token volume nor total compute. D--F also changes reference identity and placement, so the comparison does not isolate the value of adaptive selection.

\begin{figure}[t]
\centering
\includegraphics[width=\linewidth]{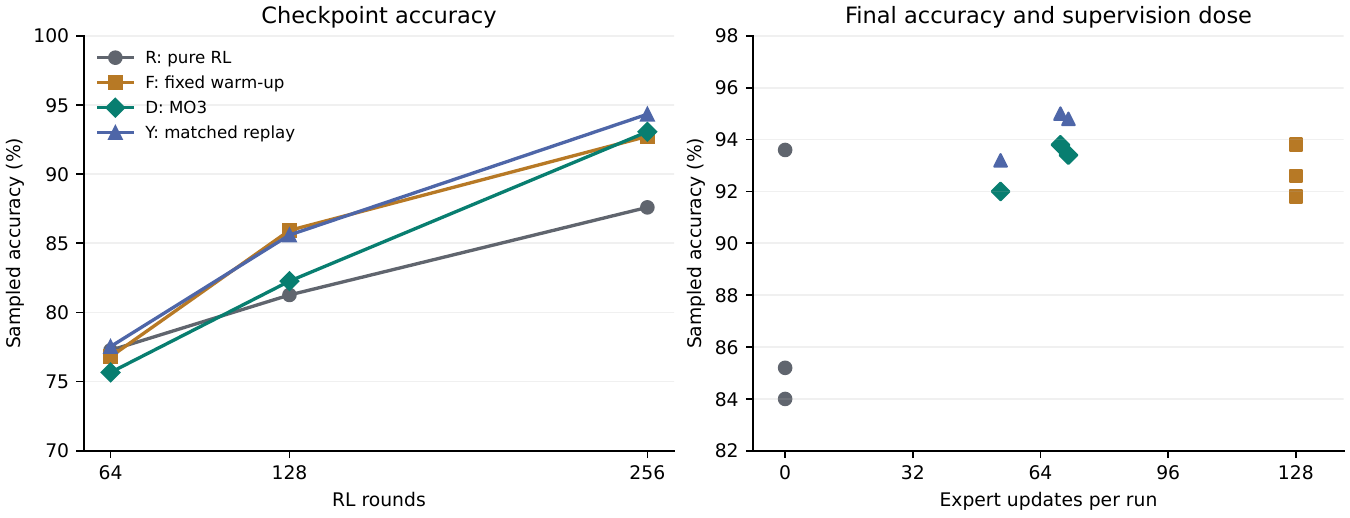}
\caption{Completed Panel B evaluation. Left: checkpoint means across three rollout seeds; intermediate Y checkpoints already incorporate D's entire final demonstration sequence. Right: individual-seed final accuracies against actual expert-update counts. No interpolated checkpoints or additional runs are included.}
\label{fig:v11}
\end{figure}

\subsection{Paired uncertainty and the matched replay result}
\begin{table}[t]
\centering
\caption{Panel B final paired differences in percentage points. D--Y and D--R are primary (97.5\% intervals); D--F is secondary (95\%). Problem-only intervals condition on the trained seeds; two-way intervals additionally resample the three rollout seeds.}
\label{tab:contrasts}
\small
\begin{tabular}{lrrll}
\toprule
Contrast & Mean & Level & Problem-only interval & Two-way interval\\
\midrule
D--Y & $-1.27$ & 97.5\% & $[-2.73,\ 0.20]$ & $[-3.07,\ 0.60]$\\
D--R & $+5.47$ & 97.5\% & $[3.33,\ 7.67]$ & $[-2.00,\ 11.60]$\\
D--F & $+0.33$ & 95\% & $[-1.20,\ 2.07]$ & $[-1.93,\ 2.93]$\\
\bottomrule
\end{tabular}
\end{table}

Against R, the per-seed differences are $+8.60$, $-1.60$, and $+9.40$ points. The problem-only interval excludes zero, but the two-way interval does not (Table~\ref{tab:contrasts}). The two intervals answer different questions: the former conditions on the observed trained models, the latter includes rollout-seed variability. The disagreement cautions against treating 1,500 sampled responses as 1,500 independent training replications. Against F, the differences are $+2.00$, $-0.60$, and $-0.40$ points, so the small positive mean is not a consistent per-seed win.

Y obtains 1,415/1,500 correct responses, beating D by 1.20, 1.20, and 1.40 points across the three seeds. The direction is consistent in the observed runs, although the D--Y two-way 97.5\% interval still includes zero. The result gives no evidence that dynamic placement improves on upfront replay of the same realized sequence. Nor does it invalidate the observed gains over R and F, which answer different comparisons.

One explanation is that upfront references influence more subsequent RL rounds and their sampled trajectories, while late dynamic updates leave fewer opportunities for downstream practice. Another is interaction between supervised gradients and the evolving RL optimizer state. These are hypotheses, not identified mechanisms: the study lacks the timing and gradient diagnostics needed to choose among them. Y's use of D's complete realized sequence must also be weighed when discussing deployment or end-to-end selection cost.

\subsection{Independent short-run reassessment and checkpoint behavior}
On Panel A, D obtains 594/800 (74.25\%), R 582/800 (72.75\%), F 593/800 (74.13\%), and Y 592/800 (74.00\%). D's two seed scores are both 297/400; R scores 291/400 and 291/400, F 296/400 and 297/400, and Y 297/400 and 295/400. D exceeds R by 1.50 points and stays close to both supervision controls. The two-way 95\% intervals are $[-0.88,3.75]$ for D--R, $[-2.12,2.25]$ for D--F, and $[-2.12,2.75]$ for D--Y. The broader short-run panel thus preserves the positive mean direction against R without resolving the small differences among supervision schedules.

Panel B checkpoint means for R/F/D/Y are 77.27/76.80/75.67/77.53\% at round 64 and 81.27/85.93/82.27/85.60\% at round 128. D is not uniformly better throughout training: it trails R at round 64 and F at both intermediate checkpoints. The terminal comparison uses the frozen endpoint rather than selecting the checkpoint with the largest observed gain, and intermediate Y comparisons remain unequal in accumulated supervision dose. Full per-seed checkpoint scores, difficulty breakdowns, and costs appear in Appendix~\ref{app:expanded}.

\section{Cross-Panel Synthesis: Where the Gain Comes From}\label{sec:synthesis}
Read together, the panels turn the three axes from a checklist into an explanation: dose sets how much accuracy is available, placement sets the price paid for it, and adaptive triggering turns out to buy cheap selection rather than accuracy. Before drawing that conclusion, the scope of the comparison matters. The three panels differ in difficulty, and only two of them share trained models. The eight 256-round arms of Section~\ref{sec:followup} were evaluated unchanged on AIME 2024, so the development column and the AIME column of Table~\ref{tab:panels} are two measurements of the same checkpoints rather than two independent replications. The development panel is the 100 unused official training problems of Section~\ref{sec:followup}, a different set from the 100-problem algebra test panel used for the short-run reassessment. Sharing checkpoints helps a dose argument by removing retraining variability from the comparison, and limits a generalization argument because both columns come from one training corpus and one model.

\begin{table}[t]
\centering
\caption{Same checkpoints, two panels. Development accuracy uses 100 development problems with two seeds and two responses each (400 responses per arm). AIME 2024 uses all 30 problems with two seeds and eight responses each (480 responses per arm). Expert updates are listed in seed order 1301, 1319. The initial model is evaluated before any training. Y6 is the matched replay arm produced by retraining the four arms on one worker; its development figure comes from that batch, and its seed 1301/1319 checkpoints are byte-identical to the Panel B replay models, so its AIME entry is the two-seed mean from the three-seed replay evaluation in Table~\ref{tab:aime3seed}.}
\label{tab:panels}
\small
\begin{tabular}{llccc}
\toprule
Supervision & Role & Expert updates & Development & AIME 2024\\
\midrule
Initial model & none & 0 & -- & 3.54\%\\
R & pure RL & 0, 0 & 94.25\% & 11.04\%\\
F32 & warm-up, low dose & 32, 32 & 94.50\% & 9.79\%\\
F128 & warm-up, high dose & 128, 128 & 95.75\% & 15.62\%\\
\midrule
D2 & adaptive, $h=2$ & 16, 11 & 94.50\% & 13.54\%\\
D6 & adaptive, $h=6$ & 69, 54 & 95.25\% & 11.67\%\\
Y6 & replay of D6's sequence & 69, 54 & 95.75\% & 14.38\%\\
D6strong & adaptive, stricter tokens & 65, 51 & 95.75\% & 13.12\%\\
H32D6 & warm-up then adaptive & 96, 88 & 93.00\% & 10.62\%\\
H32D2 & warm-up then adaptive & 50, 52 & 90.50\% & 6.25\%\\
\bottomrule
\end{tabular}
\end{table}

\subsection{Dose Is the Engine, Visible Only Where There Is Headroom}
The first turn of the story is the dose ladder, because it changes one thing: whether the model receives 32 or 128 supervised updates before reinforcement learning. Quadrupling that number moves the development panel from 94.50\% to 95.75\%, an increase of 1.25 points, and AIME 2024 from 9.79\% to 15.62\%, an increase of 5.83 points (Table~\ref{tab:panels}). This is the dose term of Eq.~\eqref{eq:dose}: four times as many aligned expert terms, with the fixed warm-up family holding the reference set and the state distribution comparable. The AIME difference is the larger and better determined one: with the question as the resampling unit and 16 samples per question, the paired F32--F128 difference has a 95\% interval of $[-9.6,-2.7]$ points, which excludes zero. The development difference of five responses sits well inside sampling noise for that panel.

The asymmetry follows from the bounded-accuracy account of Eq.~\eqref{eq:headroom}. On the development panel, pure reinforcement learning already reaches 94.25\%, leaving 5.75 points of headroom, and the smallest resolvable step is 0.25 points from a single response, so a supervision effect of a few points cannot be distinguished from noise in that window. AIME 2024, where the initial model solves 3.54\% of sampled responses, leaves almost the entire range available. Dose effects that are invisible in distribution can be large out of distribution, and a saturated in-distribution panel is a poor instrument for detecting them.

A second observation blocks the tempting summary that more supervision is simply better. The two hybrid arms receive more expert updates than D6, namely 96 and 88 against 69 and 54, yet score lower on both panels: H32D6 reaches 93.00\% and 10.62\%, against 95.25\% and 11.67\% for D6. Adding warm-up updates before a triggered schedule is not the same intervention as adding them to a fixed schedule. The alignment term of Eq.~\eqref{eq:dose} explains why term count alone does not order across families: changing the schedule changes the states at which expert gradients are evaluated and which problems trigger, so the added terms can carry lower alignment. Dose orders outcomes within a schedule family, and interacts with selection rather than subsuming it.

\subsection{Placement Before RL Reaches the High-Dose Warm-Up at 48\% of the Expert Updates}
Dose tells us how much accuracy is on the table; the second turn asks what it costs to collect. Two batches test placement with reference identity, reference order, and update count held fixed, and both point toward applying the selected demonstrations before reinforcement learning. In Panel B, Y replays the sequence that D actually selected before training and obtains 94.33\% against 93.07\% for D (Table~\ref{tab:final}). This is the exposure-horizon experiment of Section~\ref{sec:MATHplacement}: the two schedules share the same nominal dose and references, but every term of Y has horizon $K$ whereas D's terms have horizons $K-k_j\le K-1$, so Eq.~\eqref{eq:effdose} predicts $Y\ge D$. The per-seed differences are $+1.20$, $+1.20$, and $+1.40$ points in favour of replay, so the direction is identical in all three seeds; the corresponding two-way 97.5\% interval for D--Y, $[-3.07,0.60]$, includes zero because three training runs cannot pin down a difference of about one and a quarter points. In the same batch Y also exceeds the 128-update warm-up F (92.73\%) by 1.60 points while using 64.67 instead of 128 expert updates per run, about half the supervision.

The second batch retrains all four arms on one worker, so no hardware or software version difference separates them, and re-derives the replay sequence from the interleaved run's own trigger log. It reproduces the three fixed-dose arms to within 0.00 points (F32 94.50\%, F128 95.75\%, D6 95.25\%), making the development panel a replication rather than a new measurement, and places the replay arm at 95.75\% against 95.25\% for interleaving. That is two responses out of 400: eight questions favour replay, six favour interleaving, 86 are identical, and the seed-level differences are $-0.50$ and $+1.50$ points, with a paired interval over questions of $[-1.25,2.25]$. The decisive result in this batch is about cost. Replay matches the 128-update warm-up exactly, with a per-question comparison of eight wins, eight losses, and 84 ties, while using 61.5 expert updates on average instead of 128, about 48\% of the supervision. Placing expert demonstrations before RL therefore preserves the accuracy of a fully dosed warm-up at roughly half the expert-update cost; the accuracy gap between replay and interleaving is not resolvable on this panel, which retains only about four points of headroom.

An independent three-seed check on AIME 2024 tests whether the cost advantage survives at the difficulty where the dose effect is largest (Table~\ref{tab:aime3seed}). Replay reaches 14.03\%, statistically indistinguishable from F128's 14.86\% (Y$-$F $-0.83$ points, paired question bootstrap 95\% interval $[-4.58,3.06]$) while using on average 64.67 expert updates against 128, and exceeds pure RL (8.89\%, $+5.14$ points, interval $[0.83,10.00]$). Against the triggered rule D6 (12.64\%), replay is ahead by $1.39$ points, better on 10 questions, worse on 4, and tied on 16, and higher in two of three seeds; the 30-question interval $[-0.83,3.61]$ nevertheless spans zero. The placement control therefore points the same way out of distribution and preserves the cost advantage, without resolving the replay-versus-interleaving gap on a 30-problem panel. In the same three-seed matrix, F128 exceeds R by $5.97$ points ($[2.92,9.44]$) and D6 exceeds R by $3.75$ points ($[0.69,7.22]$); the adaptive estimate D6$-$F128 is $-2.22$ points ($[-5.00,0.83]$), directionally below the fixed warm-up but no longer excluding zero once the third seed is included.

\begin{table}[t]
\centering
\caption{AIME 2024 matched-replay check. All 30 problems, three seeds (1301, 1319, 1327), eight responses per problem per seed, 720 responses per arm. Replay Y uses the sequence selected by D6 and average 64.67 expert updates; F128 uses 128. The two-seed entries of Table~\ref{tab:panels} are the primary dose comparison and remain unchanged; adding seed 1327 moves F128 from 15.62\% to 14.86\% and D6 from 11.67\% to 12.64\%. Intervals are paired question-level bootstrap 95\% intervals over 30 questions (20,000 resamples), not a substitute for independent training runs.}
\label{tab:aime3seed}
\small
\begin{tabular}{lcccc}
\toprule
Arm & Correct by seed & Responses & Accuracy & Contrast vs Y\\
\midrule
Y & 39, 30, 32 & 101/720 & 14.03\% & --\\
F128 & 34, 41, 32 & 107/720 & 14.86\% & Y$-$F $-0.83$ $[-4.58,3.06]$\\
D6 & 31, 25, 35 & 91/720 & 12.64\% & Y$-$D $+1.39$ $[-0.83,3.61]$\\
R & 14, 39, 11 & 64/720 & 8.89\% & Y$-$R $+5.14$ $[0.83,10.00]$\\
\bottomrule
\end{tabular}
\end{table}

The direction agrees with an independent report that a sequential supervised-then-reinforced schedule outperforms synchronous mixing in a comparable mathematical-reasoning setting \citep{ding2026rethinking}. The horizon account makes the intuition precise: upfront references enter the sampling distribution of every subsequent reinforcement round, whereas an interleaved update arrives after most of the practice has happened, so the same nominal dose carries a smaller effective dose. A competing possibility is that supervised gradients computed against an evolving optimizer state interfere with momentum built up by autonomous updates; the present data cannot separate sufficient alignment at later states from interference, because the gradient-level diagnostics that would distinguish them were not collected.

Two cautions bound the claim. Y uses D's realized sequence, so it is a retrospective construction that cannot be run without first observing a triggered run; it is a scientific control, not a deployable schedule. The three-seed AIME replay check moves the placement question to the difficulty where the dose effect is largest, but its 30 questions resolve only a directional replay-versus-interleaving difference; the cost advantage over the full warm-up is the tighter finding, and it remains development evidence rather than a frozen confirmation test.

\subsection{The Trigger Buys Labels, Not Accuracy}
The third turn returns to the intuitive suspect. If state-dependent timing were the productive ingredient, the triggered arms should beat a fixed schedule that receives equal or more supervision; Section~\ref{sec:MATHtrigger} predicts the opposite because the gate changes selection and term count but not the exposure horizon. Collecting the adaptive arms against the strongest fixed baseline gives a consistent answer in that predicted direction. The adaptive rule is an effective way to economize supervision: D uses 194 expert updates across three seeds against 384 for F, a 49.48\% reduction, and stays within 0.33 points of F on Panel B ($+0.33$, with per-seed differences $+2.00$, $-0.60$, $-0.40$ and two-way interval $[-1.93,2.93]$). On the development panel D6 is 0.50 points below F128 and D6strong ties it; on AIME 2024, the initial two-seed batch put D6 3.96 points below F128 with paired interval $[-7.5,-0.4]$ excluding zero, while adding the third seed moves the three-seed estimate to $-2.22$ points (95\% interval $[-5.00,0.83]$, spanning zero), so the out-of-distribution deficit is directional rather than resolved. Both D2 and D6strong remain below F128 in the two-seed matrix with intervals spanning zero.

What the adaptive rule does not do is buy accuracy beyond a fixed warm-up. Where the panels resolve a difference, the direction runs against adaptive selection; where they do not, the adaptive arms are statistically indistinguishable from a fixed schedule that simply uses more supervision. No panel shows adaptive timing producing accuracy that a fixed schedule of equal or larger dose fails to produce. With the replay result, this settles the attribution: dose supplies the accuracy, placement determines the cost, and the trigger is best read as a label-efficient selector of which demonstrations to use.

\subsection{What the Evidence Does and Does Not Support}
The development and AIME columns are development evidence. AIME 2024 was declared a development panel when its batch was launched, and its 30 questions carry 3.3 points each, with seed swings reaching ten points on the pure-reinforcement arm. Differences below roughly five points on that panel should be read as directional only. Within that scope the positive findings are concrete: in the frozen two-seed ladder, quadrupling the warm-up dose raises AIME 2024 accuracy by 5.83 points with an interval excluding zero, and upfront replay matches the 128-update warm-up at 48\% of the expert updates; a three-seed AIME check repeats the pattern (14.03\% versus 14.86\% for the full warm-up, interval spanning zero) and is directionally above the triggered rule (12.64\%). The narrower statement both panels support is that a fixed 128-update warm-up matches or exceeds every adaptive variant tested, at a larger supervision count, and that supervision dose produces its clearest effect on the harder panel; the three-seed D6$-$F128 difference is negative, but its interval spans zero. A confirmatory claim about placement requires a freshly frozen benchmark, a pre-registered primary contrast, and matched-replay arms evaluated on that benchmark.

\section{Limitations and Discussion}
\paragraph{What the story establishes.}
The opening question was which part of a combined expert-supervision recipe produces the gain. Within a single 7B model and one training corpus, the decomposition gives a consistent answer: accuracy travels with dose and placement, while the triggered rule is a compact selector. More expert supervision improves reasoning, and the improvement is much larger out of distribution: moving from 32 to 128 warm-up updates raises AIME 2024 by 5.83 points with a paired interval excluding zero. Applying the selected demonstrations before reinforcement learning preserves that accuracy while using about half the expert updates, matching a 128-update warm-up with 61.5 updates on average. Together these yield a simple allocation rule: supervise before RL, and increase the dose when out-of-distribution problems are the target. The remaining paragraphs state what the design does not yet settle.

\paragraph{What the decomposition does not settle.}
The three axes are separated, not fully crossed. Dose is varied only inside the fixed warm-up family and only at two levels, 32 and 128, so the shape of the dose response between and beyond those points is unknown. Within that ladder, dose and reference-set size move together: 128 updates means 128 distinct reference solutions, so the ladder cannot tell whether the gain comes from more optimization steps or from broader coverage of problem types. Placement is matched at one dose, in two in-distribution batches and in a three-seed AIME 2024 development check; the latter is statistically indistinguishable from the high-dose warm-up and directionally ahead of interleaving, but its 30 questions cannot resolve the replay-versus-interleaving contrast, and no matched replay has been run on a frozen hard confirmation benchmark. Both replay constructions are retrospective, since their sequence can only be constructed after observing a triggered run. Adaptivity is tested with four rules, none tuned on the confirmation panels, but a different gating statistic might behave differently.

\paragraph{Scale and selection.}
The threshold was selected on a reused development panel, while the subsequent algebra test panels were frozen before their outcomes were inspected. AIME 2024 was declared development evidence when its batch was launched and cannot serve as confirmation. The study remains a single-model, single-corpus investigation with two or three rollout seeds sharing one initialization; bootstrap resampling cannot substitute for additional independent training runs or measure initialization variability. The selected, difficulty-balanced population is not the full MATH benchmark.

\paragraph{Attribution.}
The adaptive rule jointly selects content, dose, and placement, so D--F entangles all three. Y matches the realized demonstration sequence and count, removing content and dose from that one comparison, but Y remains retrospective and state dependent. Its advantage is therefore evidence about placement, not a deployable schedule, and it is not grounds for claiming that the triggered rule is useless: on AIME the adaptive arms still exceed the initial model and the low-dose warm-up by wide margins. What the panels do not support is the stronger claim that state-dependent timing is the productive ingredient. The mathematical account of Section~5 is a first-order organizing model, not a measured mechanism: its alignment terms $\kappa_j$, exposure weights $w_h$, and error-reduction fractions $\tau_P(m)$ are not estimated, so it explains the ordering of the observed results and yields predictions rather than a gradient-level proof.

\paragraph{Objective and supervision.}
Answer equivalence verifies an outcome, not the validity of every reasoning step. Public references can use styles poorly aligned with the student or omit intermediate justification. The fixed expert learning rate and the single-step intervention were not systematically optimized, and the four adaptive rules differ in more than their threshold. A stronger or better-shaped supervision dose might help or harm; the current evidence cannot predict which, and the hybrid arms show that adding updates to the wrong schedule can reduce accuracy.

\paragraph{External validity and resources.}
Our deterministic single-GPU implementation differs from distributed, multi-epoch training systems. We have not reproduced the competing selective-supervision systems discussed in Section~2, evaluated other teachers, or matched total training compute. Recorded training duration and generated-token counts are provided for transparency, but differing response lengths, worker conditions, and excluded failed-attempt costs prevent a controlled compute-efficiency claim. F and D consume different references and supervised token volumes, and the 49.48\% reduction concerns expert-update count specifically.

The contribution is therefore best stated as a causal story about allocation rather than as a new ingredient: dose and placement carry the gain---a 5.83-point out-of-distribution improvement from quadrupling supervision, and a 48\% expert-update cost for matching a high-dose warm-up when demonstrations precede RL---while a state-dependent selection rule buys label efficiency rather than accuracy. A wider seed study, an independently chosen equal-dose reference set, a dose ladder with more than two rungs, and matched-replay arms on a hard confirmatory benchmark would determine how far each statement extends. These are future tests, not evidence already supplied by this experiment.

\section{Conclusion: Teach More, Teach Earlier}
The question that opened this paper was which part of a combined expert-supervision recipe produces its gain. Holding the training problems, sampling procedure, verifier, and group-relative kernel fixed for a 7B mathematical reasoning model, we separated dose, placement, and adaptivity across an algebra test panel, a development panel, and AIME 2024. The answer redistributes credit among the three: dose supplies the accuracy, placement determines how cheaply it is bought, and the adaptive trigger that looked like the protagonist is a label-efficient selector of demonstrations.

Dose produced the largest gain where reasoning is hardest: moving from 32 to 128 warm-up updates raised AIME 2024 accuracy by 5.83 points (from 9.79\% to 15.62\%, paired interval excluding zero in the frozen two-seed ladder), against 3.54\% for the initial model and 11.04\% for pure RL, while the saturated development panel rose by 1.25 points. Placing expert updates before reinforcement learning preserved this high accuracy at half the cost: replaying the selected demonstrations up front reached 94.33\% against 93.07\% for interleaving on the algebra test, with the same direction in all three seeds, and in a matched retraining tied the 128-update warm-up exactly while using 61.5 of 128 expert updates, 48\% of the supervision; a three-seed AIME check points the same way, with replay at 14.03\% against 14.86\% for the full warm-up (interval spanning zero) and 8.89\% for pure RL (interval excluding zero). Adaptive triggering reduced update count without exceeding fixed warm-up on any panel: $+0.33$ points on the algebra test with an interval spanning zero, $-0.50$ on the development panel, and on AIME 2024 $-3.96$ points in the two-seed development batch and $-2.22$ points across three seeds (interval spanning zero).

The resulting recipe is simple and directly testable: select a compact set of demonstrations, apply them before reinforcement learning, and scale the dose when out-of-distribution transfer is the target. State-dependent timing remains a practical way to reduce the number of expert updates, but accuracy is carried by dose and placement---which is where future work on larger models, broader corpora, and higher-dose ladders should focus its measurements.

\section*{Reproducibility and Tool Assistance}
The accompanying draft sources identify the pilot summaries, completed frozen-protocol results, and hashes used to assemble the reported tables and figures. The final report and summary hashes were checked against the analysis-completion marker, and evaluation records were independently recounted for this revision. These materials do not constitute a public code release. Language-model assistance was used to organize evidence, draft and translate the manuscript, and prepare document-generation code. This working manuscript awaits final author review.

\appendix
\section{Implementation Contract}
The autonomous AdamW configuration uses learning rate $10^{-5}$, betas $(0.9,0.999)$, epsilon $10^{-8}$, zero weight decay, and global gradient-norm clipping at one. The expert step uses direct SGD with learning rate $0.01$ and global norm clipping at one, without momentum. Restoring autonomous state after an expert step does not restore the old model parameters: the parameter change is the intended intervention.

Deterministic math scaled-dot-product attention is used; flash, memory-efficient, and cuDNN attention paths are disabled, as is TF32. The CUDA workspace setting is \nolinkurl{CUBLAS_WORKSPACE_CONFIG=:4096:8}. These settings support paired comparisons in the recorded environment, but do not guarantee bitwise equivalence on arbitrary hardware or future library versions.

For reproducibility, a trajectory record should include the problem ID, round, reward vector, correct count, gate decision, allowance counter, reference identity, and expert-step count. It should also distinguish the pre-RL gate observation from the post-RL parameters used by the expert loss. Evaluation records require method, training seed, problem ID, sample index, sampling seed, raw answer, extracted answer, and verifier result. Missing records must not silently reduce a denominator.

\section{Reading the Paired Pilot}
\begin{table}[h]
\centering
\caption{D6 paired response changes. ``Gain'' denotes baseline incorrect / D6 correct; ``loss'' denotes the reverse.}
\begin{tabular}{llrrr}
\toprule
Baseline & Seed & Gains & Losses & Difference (points)\\
\midrule
D4 & 1201 & 2 & 0 & +3.33\\
D4 & 1213 & 2 & 0 & +3.33\\
R & 1201 & 1 & 1 & 0.00\\
R & 1213 & 4 & 0 & +6.67\\
F & 1201 & 1 & 1 & 0.00\\
F & 1213 & 2 & 0 & +3.33\\
\bottomrule
\end{tabular}
\end{table}
Common evaluation seeds create a reproducible coupling between samples from different policies. They do not make the resulting token sequences identical, and a single coupled outcome is not a deterministic property of the underlying problem. The complete table is provided to expose the small number of changed responses behind the pooled differences. No binomial test treating all 120 responses as independent problems is used.

\input{v11_appendix.tex}

\bibliographystyle{plainnat}
\bibliography{references}
\end{document}

%% file: v11_appendix.tex
\section{Expanded Evaluation Details}\label{app:expanded}

\subsection{Complete checkpoint scores}

Table~\ref{tab:allcheckpoints} reports every Panel B evaluation. Panel A's eight results are reported in Section~\ref{sec:followup}. No intermediate checkpoint was used to choose the final endpoint.

\begin{table}[htbp]\centering\small

\caption{All Panel B checkpoint scores. Each cell is correct responses out of 500.}\label{tab:allcheckpoints}

\begin{tabular}{lrrrrr}

\toprule

Round & Seed & R & F & D & Y\\

\midrule

64 & 1301 & 394/500 & 371/500 & 394/500 & 412/500\\

64 & 1319 & 380/500 & 403/500 & 374/500 & 373/500\\

64 & 1327 & 385/500 & 378/500 & 367/500 & 378/500\\

128 & 1301 & 406/500 & 397/500 & 401/500 & 460/500\\

128 & 1319 & 402/500 & 449/500 & 422/500 & 408/500\\

128 & 1327 & 411/500 & 443/500 & 411/500 & 416/500\\

256 & 1301 & 426/500 & 459/500 & 469/500 & 475/500\\

256 & 1319 & 468/500 & 463/500 & 460/500 & 466/500\\

256 & 1327 & 420/500 & 469/500 & 467/500 & 474/500\\

\bottomrule

\end{tabular}

\end{table}

\subsection{All paired contrasts}

\begin{table}[htbp]\centering\small

\caption{Complete paired effects and bootstrap intervals in percentage points. Final Panel B D--Y and D--R use 97.5\%; all other intervals use 95\%.}\label{tab:allcontrasts}

\begin{tabular}{lrlrll}

\toprule

Panel & Round & Contrast & Mean & Problem-only & Two-way\\

\midrule

A & 16 & D--Y & +0.25 & [-1.50, +2.00] & [-2.12, +2.75]\\

A & 16 & D--R & +1.50 & [-0.50, +3.38] & [-0.88, +3.75]\\

A & 16 & D--F & +0.12 & [-1.50, +1.75] & [-2.12, +2.25]\\

B & 64 & D--Y & -1.87 & [-3.53, -0.20] & [-5.00, +0.80]\\

B & 64 & D--R & -1.60 & [-2.93, -0.27] & [-4.20, +0.80]\\

B & 64 & D--F & -1.13 & [-3.93, +1.53] & [-6.87, +5.00]\\

B & 128 & D--Y & -3.33 & [-5.27, -1.40] & [-11.60, +3.33]\\

B & 128 & D--R & +1.00 & [-0.80, +2.80] & [-2.33, +4.60]\\

B & 128 & D--F & -3.67 & [-5.87, -1.53] & [-8.07, +1.00]\\

B & 256 & D--Y & -1.27 & [-2.73, +0.20] & [-3.07, +0.60]\\

B & 256 & D--R & +5.47 & [+3.33, +7.67] & [-2.00, +11.60]\\

B & 256 & D--F & +0.33 & [-1.20, +2.07] & [-1.93, +2.93]\\

\bottomrule

\end{tabular}

\end{table}

\subsection{Difficulty and failure categories}

\begin{table}[htbp]\centering\small

\caption{Final Panel B accuracy by difficulty, pooled across seeds. Each level contains 50 distinct problems, two responses per seed, and three seeds.}\label{tab:difficulty}

\begin{tabular}{lrrrr}

\toprule

Level & R & F & D & Y\\

\midrule

1 & 296/300 & 293/300 & 298/300 & 299/300\\

2 & 264/300 & 280/300 & 276/300 & 281/300\\

3 & 277/300 & 287/300 & 296/300 & 295/300\\

4 & 266/300 & 287/300 & 282/300 & 289/300\\

5 & 211/300 & 244/300 & 244/300 & 251/300\\

\bottomrule

\end{tabular}

\end{table}

\begin{table}[htbp]\centering\small

\caption{Final Panel B verifier counts, out of 1,500 per method. Other failures aggregate non-correct statuses other than semantic wrong. The truncated flag is an overlapping diagnostic, not an additional outcome category.}\label{tab:failures}

\begin{tabular}{lrrrr}

\toprule

Method & Correct & Wrong & Other failures & Truncated flag\\

\midrule

R & 1314 & 174 & 12 & 6\\

F & 1391 & 101 & 8 & 5\\

D & 1396 & 99 & 5 & 4\\

Y & 1415 & 83 & 2 & 1\\

\bottomrule

\end{tabular}

\end{table}

\subsection{Training cost and zero-advantage rounds}

\begin{table}[htbp]\centering\small

\caption{Recorded Panel B training measurements. Times exclude some initialization and evaluation overhead; generated tokens are rollout tokens, not the number of supervised reference tokens.}\label{tab:costs}

\begin{tabular}{lrrrrr}

\toprule

Seed & Method & Expert steps & Seconds & Generated tokens & Zero-advantage\\

\midrule

1301 & R & 0 & 8636.5 & 323,498 & 156/256\\

1301 & F & 128 & 12879.9 & 474,835 & 139/256\\

1301 & D & 69 & 10498.8 & 403,776 & 157/256\\

1301 & Y & 69 & 13152.1 & 571,969 & 175/256\\

1319 & R & 0 & 10437.5 & 413,343 & 162/256\\

1319 & F & 128 & 15144.0 & 608,493 & 164/256\\

1319 & D & 54 & 11269.0 & 422,901 & 165/256\\

1319 & Y & 54 & 11051.2 & 442,821 & 159/256\\

1327 & R & 0 & 10186.1 & 388,497 & 147/256\\

1327 & F & 128 & 13928.2 & 557,828 & 167/256\\

1327 & D & 71 & 11064.3 & 428,115 & 151/256\\

1327 & Y & 71 & 12167.7 & 470,377 & 167/256\\

\bottomrule

\end{tabular}

\end{table}

For the added short-run Y branches, seed 1201 uses 4 expert updates, 528.5 training seconds, 20,801 generated tokens, and 8/16 zero-advantage rounds; seed 1213 uses 6 updates, 598.7 seconds, 20,763 tokens, and 7/16 zero-advantage rounds.

The final recovery execution records 15.23 new GPU-hours and 115.48 GPU-hours for its 52 reused completed tasks. These cover task-level initialization, contracts, training, evaluation, and I/O as recorded, but exclude earlier interrupted attempts and the original pilot training reused by Panel A. They are not the total end-to-end project cost. Y additionally depends on D's completed trajectory to select its references; Y's own training duration omits this prerequisite.

The historical worker and storage interruptions were handled through immutable recovery directories. Finished tasks were linked and hash-checked; incomplete evaluations were rerun in full. Three incomplete training branches were restarted from the original initial state because saved adapter checkpoints did not contain the full optimizer and RNG states required for exact continuation. The scientific settings remained frozen. Recovery overhead is not attributed to an algorithmic effect.

Zero-advantage counts include both all-correct and all-incorrect groups. They neither measure useful learning directly nor imply that Adam leaves the parameters unchanged.

%% file: main.bbl
\begin{thebibliography}{17}
\providecommand{\natexlab}[1]{#1}
\providecommand{\url}[1]{\texttt{#1}}
\expandafter\ifx\csname urlstyle\endcsname\relax
  \providecommand{\doi}[1]{doi: #1}\else
  \providecommand{\doi}{doi: \begingroup \urlstyle{rm}\Url}\fi

\bibitem[Ding et~al.(2026)]{ding2026rethinking}
Ding et~al.
\newblock Rethinking expert trajectory utilization in {LLM} post-training for
  mathematical reasoning.
\newblock In \emph{Proceedings of the 60th Annual Meeting of the Association
  for Computational Linguistics}, pages 33081--33106, 2026.
\newblock \doi{10.18653/v1/2026.acl-long.1528}.
\newblock URL \url{https://aclanthology.org/2026.acl-long.1528/}.

\bibitem[Fu et~al.(2025)]{fu2026srft}
Fu et~al.
\newblock {SRFT}: A single-stage method with supervised and reinforcement
  fine-tuning for reasoning, 2025.
\newblock URL \url{https://arxiv.org/abs/2506.19767}.

\bibitem[Fu et~al.(2026)Fu, Jiang, Song, Wang, Zhu, and Zhao]{fu2026tsrl}
Yuqian Fu, Kaiwen Jiang, Zijun Song, Jiawei Wang, Yuanheng Zhu, and Dongbin
  Zhao.
\newblock {TSRL}: Trigger-based supervised reinforcement learning for continual
  agent training, 2026.
\newblock URL \url{https://arxiv.org/abs/2610.17726}.

\bibitem[Hendrycks et~al.(2021)Hendrycks, Burns, Kadavath, Arora, Basart, Tang,
  Song, and Steinhardt]{hendrycks2021math}
Dan Hendrycks, Collin Burns, Saurav Kadavath, Akul Arora, Steven Basart, Eric
  Tang, Dawn Song, and Jacob Steinhardt.
\newblock Measuring mathematical problem solving with the {MATH} dataset, 2021.
\newblock URL \url{https://arxiv.org/abs/2103.03874}.

\bibitem[Hester et~al.(2017)Hester, Vecerik, Pietquin, Lanctot, Schaul, Piot,
  Horgan, Quan, Sendonaris, Dulac-Arnold, Osband, Agapiou, Leibo, and
  Gruslys]{hester2018dqfd}
Todd Hester, Matej Vecerik, Olivier Pietquin, Marc Lanctot, Tom Schaul, Bilal
  Piot, Dan Horgan, John Quan, Andrew Sendonaris, Gabriel Dulac-Arnold, Ian
  Osband, John Agapiou, Joel~Z. Leibo, and Audrunas Gruslys.
\newblock Deep q-learning from demonstrations, 2017.
\newblock URL \url{https://arxiv.org/abs/1704.03732}.
\newblock Presented at AAAI 2018.

\bibitem[Hu et~al.(2021)Hu, Shen, Wallis, Allen-Zhu, Li, Wang, Wang, and
  Chen]{hu2021lora}
Edward~J. Hu, Yelong Shen, Phillip Wallis, Zeyuan Allen-Zhu, Yuanzhi Li, Shean
  Wang, Lu~Wang, and Weizhu Chen.
\newblock {LoRA}: Low-rank adaptation of large language models, 2021.
\newblock URL \url{https://arxiv.org/abs/2106.09685}.

\bibitem[Liu et~al.(2025)Liu, Farina, and Ozdaglar]{liu2025uft}
Liu, Gabriele Farina, and Asuman Ozdaglar.
\newblock {UFT}: Unifying supervised and reinforcement fine-tuning, 2025.
\newblock URL \url{https://arxiv.org/abs/2505.16984v2}.
\newblock Version 2, revised October 19, 2025.

\bibitem[Ma et~al.(2026)]{ma2026relift}
Ma et~al.
\newblock Learning what reinforcement learning can't: Interleaved online
  fine-tuning for hardest questions, 2026.
\newblock URL \url{https://arxiv.org/abs/2506.07527v3}.
\newblock Version 3, revised March 11, 2026.

\bibitem[Schulman et~al.(2017)Schulman, Wolski, Dhariwal, Radford, and
  Klimov]{schulman2017ppo}
John Schulman, Filip Wolski, Prafulla Dhariwal, Alec Radford, and Oleg Klimov.
\newblock Proximal policy optimization algorithms, 2017.
\newblock URL \url{https://arxiv.org/abs/1707.06347}.

\bibitem[Shao et~al.(2024)Shao, Wang, Zhu, Xu, Song, Bi, Zhang, Zhang, Li, Wu,
  and Guo]{shao2024deepseekmath}
Zhihong Shao, Peiyi Wang, Qihao Zhu, Runxin Xu, Junxiao Song, Xiao Bi, Haowei
  Zhang, Mingchuan Zhang, Y.~K. Li, Y.~Wu, and Daya Guo.
\newblock {DeepSeekMath}: Pushing the limits of mathematical reasoning in open
  language models, 2024.
\newblock URL \url{https://arxiv.org/abs/2402.03300}.

\bibitem[Wu et~al.(2026)Wu, Liu, Xiang, Luo, {Yeshani}, and Ma]{wu2026gcpo}
Hao Wu, Wei Liu, Shizhe Xiang, Jinwen Luo, {Yeshani}, and Jin Ma.
\newblock Group contrastive policy optimization: Learning beyond the
  self-exploration limit with golden answers, 2026.
\newblock URL \url{https://arxiv.org/abs/2510.07790v2}.
\newblock Version 2, revised October 22, 2026; first posted 2025.

\bibitem[Xu et~al.(2026)Xu, Zhou, Behdin, Markovic-Voronov, Sang, Li, Zhu, Du,
  Rahmattalabi, He, Na, Wang, and Geramifard]{xu2026trek}
Yuanda Xu, Zhengze Zhou, Kayhan Behdin, Jelena Markovic-Voronov, Hejian Sang,
  Xiaomin Li, Wenhui Zhu, Xinchen Du, Aida Rahmattalabi, Ran He, Sen Na,
  Zhipeng Wang, and Alborz Geramifard.
\newblock {TREK}: Distill to explore, reinforce to refine, 2026.
\newblock URL \url{https://arxiv.org/abs/2607.05339}.

\bibitem[Yang et~al.(2024)Yang, Zhang, Hui, Gao, Yu, Li, Liu, Tu, Zhou, Lin,
  Lu, Xue, Lin, Liu, Ren, and Zhang]{yang2024qwen}
An~Yang, Beichen Zhang, Binyuan Hui, Bofei Gao, Bowen Yu, Chengpeng Li,
  Dayiheng Liu, Jianhong Tu, Jingren Zhou, Junyang Lin, Keming Lu, Mingfeng
  Xue, Runji Lin, Tianyu Liu, Xingzhang Ren, and Zhenru Zhang.
\newblock {Qwen2.5-Math} technical report: Toward mathematical expert model via
  self-improvement, 2024.
\newblock URL \url{https://arxiv.org/abs/2409.12122}.

\bibitem[Yuan et~al.(2025)]{yuan2026mifo}
Yuan et~al.
\newblock Mitigating forgetting between supervised and reinforcement learning
  yields stronger reasoners, 2025.
\newblock URL \url{https://arxiv.org/abs/2510.04454v1}.

\bibitem[Zelikman et~al.(2022)Zelikman, Wu, Mu, and Goodman]{zelikman2022star}
Eric Zelikman, Yuhuai Wu, Jesse Mu, and Noah~D. Goodman.
\newblock {STaR}: Bootstrapping reasoning with reasoning, 2022.
\newblock URL \url{https://arxiv.org/abs/2203.14465}.

\bibitem[Zhang et~al.(2025)]{zhang2026chord}
Zhang et~al.
\newblock On-policy {RL} meets off-policy experts: Harmonizing supervised
  fine-tuning and reinforcement learning via dynamic weighting, 2025.
\newblock URL \url{https://arxiv.org/abs/2508.11408v1}.

\bibitem[Zhong et~al.(2026)]{zhong2026moer}
Zhong et~al.
\newblock {MOER}: Mix-policy optimization under expert prefix guidance with
  selective rollback, 2026.
\newblock URL \url{https://arxiv.org/abs/2610.30873}.

\end{thebibliography}
